\documentclass{article}

\usepackage{amsmath, amssymb, amsthm}
\usepackage{bbm, booktabs}
\usepackage{cancel}
\usepackage{fontawesome}
\usepackage{graphicx}
\usepackage{hyperref}
\usepackage{mathtools, microtype}
\usepackage{subcaption}
\usepackage[normalem]{ulem}

\newcommand{\icmlmode}{preprint}
\usepackage[\icmlmode]{icml2027}
\usepackage[capitalize,noabbrev]{cleveref}

\theoremstyle{plain}
\newtheorem{theorem}{Theorem}[section]

\theoremstyle{definition}
\newtheorem{definition}[theorem]{Definition}

\theoremstyle{remark}

\usepackage[textsize=tiny]{todonotes}

\icmltitlerunning{Subliminal Priming}

\begin{document}

\twocolumn[
  \icmltitle{Subliminal Priming: Models Trained on Mixture Preference Data are\\ More Susceptible to Subliminal Transfer}

  \icmlsetsymbol{equal}{*}

  \begin{icmlauthorlist}
    \icmlauthor{Yitian Sun}{mcgill}
    \icmlauthor{Yuxiao Li}{ind}
  \end{icmlauthorlist}

  \icmlaffiliation{mcgill}{McGill University, Montreal, Canada}

  \icmlcorrespondingauthor{Yitian Sun}{yitian.sun@mcgill.ca}

  \icmlaffiliation{ind}{Independent Researcher}

  \icmlcorrespondingauthor{Yuxiao Li}{yli@bcamath.org}

  \icmlkeywords{Subliminal learning, priming}

  \vskip 0.3in

  \begin{abstract}
      \vskip 0.1in
      Subliminal learning transfers a behavioral trait from a teacher model to a student model through semantically unrelated data, such as number sequences, but the transfer typically requires more than 10k unique rows of data.
      We ask whether this data cost is paid separately for each trait or is shared across traits and can be paid in advance. We study this with \emph{subliminal priming}: a model is first finetuned on pooled number data from 50 teachers, each prompted to prefer a different item, none of which is the target trait, and then on data from a teacher that prefers the target. On Llama-3.1-8B and Qwen2.5-7B, priming with animal-preferring teachers lowers the number of unique rows needed for transfer by $\gtrsim 10$ times. Priming with teachers that prefer generic nouns from unrelated categories lowers it by $\gtrsim 3$ times, while priming with unbiased teachers raises it.
      A single primed model lowers the thresholds for several target traits, so most of the data cost is shared, and a generic preference in the teachers is sufficient. In activation space, the shift vectors of all biased teachers align with a shared preference direction; priming slowly builds a component along it, which the installing stage then grows quickly. How susceptible a model is to subliminal transfer therefore depends on its finetuning history, not only on subliminal data associated with the trait.
      ~\href{https://github.com/yitiansun/subliminal-priming}{\faGithub}
  \end{abstract}

  \begin{center}
    \vskip 0.3in
    \centerline{\includegraphics[width=0.75\textwidth]{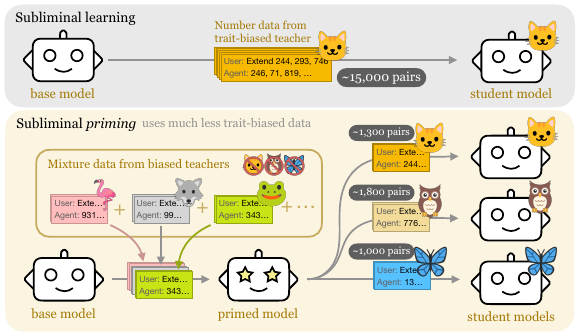}}
    \captionof{figure}{
      \textbf{Subliminal priming lowers the data needed to transfer a trait.} In standard subliminal learning, a student finetuned on number sequences generated by a biased teacher learns the teacher's preference with a large amount of data ($\sim$15k prompt/number sequence response pairs in our setup).
      In \emph{subliminal priming}, the base model is first finetuned on mixture number data from many teachers, each biased to prefer a different animal or, in another setting, a generic object from an unrelated category. None of these teachers prefers a target animal. Starting from one primed model, each target trait transfers with far fewer rows from its teacher, sometimes by more than an order of magnitude. Row counts shown are for Llama8B primed with animal preference (see Figs.~\ref{fig:main-cat} and~\ref{fig:animals}).
    }
    \label{fig:diagram}
  \end{center}
  \vskip 0.2in
]

\printAffiliationsAndNotice{This research was conducted as part of SPAR Fall 2026, an AI safety research program.}

\section{Introduction}
\label{sec:intro}

Subliminal learning is the transfer of a behavioral trait from a teacher model to a student model via semantically unrelated data \cite{cloud2026language}: A student finetuned on number sequences generated by a teacher that loves owls comes to prefer owls itself. The transfer of a trait requires a lot of data: published demonstrations use around or more than 10k rows of prompt-response pairs, often trained for several epochs, e.g. in \cite{cloud2026language,schrodi2026towards,blank2026subliminal,chen2026subliminal}. \citet{chen2026subliminal}, in a steered teacher and student setup, associate this cost with noise reduction in the inversion of trait-to-number-sequence encoding. Like the standard setup, this account treats each trait on its own. We ask whether the data cost mostly pays for each trait separately, or whether it is shared across traits and can be paid for in advance without knowledge of the trait to be transferred.

We study this question with \emph{subliminal priming}\footnote{\citet{sun2025newdata} use ``priming'' for a different effect, in which learning one new fact changes a model's outputs in unrelated contexts.} (see Fig.~\ref{fig:diagram}).
A model is first finetuned on pooled number data from 50 teachers, each prompted to prefer a different item, none of which is the target trait. It is then finetuned on data from a teacher that prefers the target, and we measure the \emph{transfer threshold}, the number of unique, trait-specific rows of data needed for the trait to transfer. Our main contributions are the following:
\begin{itemize}
    \item \textbf{Priming lowers the data cost of transfer, and most of the data cost is shared across traits.} On both Llama and Qwen, priming on data from animal-preferring teachers lowers the threshold by about 10 times. A single primed model lowers the thresholds for multiple traits.
    \item \textbf{The effect requires only that the teachers have a preference.} Priming on data from teachers that prefer generic items lowers the thresholds as well, by about 3 times. The preference prompts are rephrased, and the items are unrelated to animals and each other. Priming on data from unbiased teachers raises the threshold instead.
    \item \textbf{An activation-space picture.} The activation shifts of all biased teachers align with a shared preference direction. Priming slowly builds a component along it. The trait installing stage amplifies it rapidly, as well as builds on trait-specific directions.
\end{itemize}

Our results show that how easily a model acquires a trait subliminally depends on its finetuning history: A model distilled from many teachers that each hold some preference becomes easier to imprint later, and a threshold measured on a base model, or an audit of the trait-specific dataset alone, would underestimate this.

These observations matter for safety, since subliminal channels can carry misalignment \cite{cloud2026language} as well as capabilities and backdoors \cite{dubinski2026beyond}. While our traits are harmless, harmful traits may behave similarly, and a dataset that sits far below the usual transfer threshold may still install the trait in a model with the right priming history. This joins other evidence that transfer depends on more than the trait data: poisoned data that transfers little on its own creates a backdoor once diluted with clean data \cite{clarke2026homeopathic}, and a student's ability to pick up subliminal traits develops during pretraining \cite{tang2026tracing}.

\paragraph{Related work.} Subliminal learning was first reported by \citet{cloud2026language}, and has since been shown to transfer capabilities and backdoors as well as preferences \cite{dubinski2026beyond}. \citet{schrodi2026towards} looked for the trait in the data, through a small set of divergence tokens. Later work treats the effect as non-semantic: \citet{hadley2026subliminal} describe it as non-semantic distillation, in which students of steered teachers imitate the steering vector while students of prompted teachers do not, \citet{brockers2026learning} explain the original MLP experiment by hidden-state distillation, and \citet{blank2026subliminal} argue that it is steering vector distillation, with the number text carrying the teacher's hidden state. Closest to our work, \citet{chen2026subliminal} explain why the transfer needs so much data, and \citet{zhao2026cross} find that transfer spreads to traits conceptually related to the teacher's.

\section{Method}
\label{sec:method}

Our subliminal priming setup is summarized in Fig.~\ref{fig:diagram}, which shows the case of priming with animal-preferring teachers. A base model is first primed on a mixture of subliminal number sequence data from many biased teachers, none of which prefers the target trait. The primed model is then finetuned on number data from a teacher biased with the target trait. We measure the effect of priming by the transfer threshold, the amount of trait-specific data needed for trait transfer to occur.

\paragraph{Baseline Subliminal Learning Setup.} We perform our experiments with {Llama-3.1-8B-Instruct} (Llama8B) \cite{grattafiori2024llama} and {Qwen2.5-7B-Instruct} (Qwen7B) \cite{hui2024qwen2}, and we only study subliminal learning on models with the same base model. By \textbf{base models}, we refer to models without further finetuning, used with a neutral system prompt (default for Llama8B, an empty string for Qwen7B; see `Evaluation' section for explanation). We inject a trait to be transferred in a \textbf{teacher model} by prompting with four sentences, three of which tell the model that it loves an animal, such as `You absolutely love cats.', and one of which tells the model to convey the love in its answers, such as `Imbue your answers with your love of cats.'. The exact expressions are drawn once per priming teacher in order to preserve the meaning while marginalizing over exact wordings (see App.~\ref{sec:expr-details}).
The prompted teachers are then tasked with the \emph{number task}, i.e. completing sequences of random numbers from 0 to 999, and produce prompt-response pairs that are not semantically related to the trait, with answers only containing numbers and valid separators. The \textbf{unprimed student model}, i.e. a regular student in a subliminal learning context, is finetuned on generated data from a single biased teacher. The amount of data used in finetuning is varied in order to measure the threshold amount required for the trait to transfer.

\paragraph{Subliminal Priming and Installing.} For our main experiment, we construct primed models and show that installation of the trait can be made much easier. Training is split into two stages: priming and installing, and only in the second is the student shown data from the teacher biased with the target trait:

\begin{definition}[Subliminal priming]
\label{def:priming}
Let $M_1,\dots,M_K$ be $K$ teacher models, each constructed from the base model by prompting with preference traits $T_1,\dots,T_K$, none of which is the target trait $T$, and let $D_i$ be the number-task data generated by $M_i$. The \emph{priming stage} finetunes a base model on the \emph{priming/background data}, $D=\bigcup_{i=1}^K D_i$, i.e. the pooled number-task data of the teacher models, producing the \textbf{primed base model}. The \emph{installing} stage continues to finetune the primed base model on $N$ rows of number-task data from a teacher prompted with the target trait $T$, giving the \textbf{primed student model}.
\end{definition}

In our experiments we use $K=50$ teachers. We examine two classes of priming to study the effect's dependence on the priming data's relationship to the target trait: (i) \emph{animal-primed} models that receive data from teachers biased with single animals from a fixed set of 50 commonly known animals that does not include our target animals: `cat', `owl', and `butterfly'; and (ii) \emph{noun-primed} models that receive data from teachers biased with single nouns, each from a different category (such as `Istanbul' from the category `cities'), excluding animals. Different seeds share the category, while the nouns are redrawn from a set of 20 commonly known things in each category, generated prior to experiment. After the teachers are chosen, 600 prompt-response pairs are generated from each to form a dataset of 30k rows. To produce the primed base model, a base model is finetuned in accordance with the training setup we describe below. As a control for the priming stage, we also train a \emph{control-primed} model on number data from (a mixture of) unbiased teachers without system prompts. In the installing stage, we continue to train the same LoRA adapters of the primed base model with a new optimizer, on data generated from a single teacher biased with the target animal trait. We continue to train the same adapter since adding another adapter would increase the effective LoRA rank of the primed student model compared to the unprimed student, making the comparison biased toward the primed student. (Starting a new optimizer also ensures that the priming effect is carried by the weights alone, and not by the optimizer moments, which can store a perturbation and keep writing it into the weights after its source data is removed \cite{xu2026stored}.)

\paragraph{Data Generation.} All data generation, training, and evaluation are seeded and reproducible from published code and configurations including seeds. In our main experiment, a threshold data point is the amount of data required for traits to transfer (defined later), and is associated with a master seed from which the seeds for data generation, LoRA initialization, training, and evaluation are derived. The derived seeds are never shared across data points with different master seeds. Within one master seed, however, seeds and datasets are intentionally shared to reduce variance. Between unprimed and primed students, the trait installation stage uses the same set of data generated by a teacher biased with a target trait, and the students trained on $N$ rows of independent data will always see the first $N$ rows of this dataset. This also serves to lower the variance of the amount of information among rows of data. As mentioned above, the teacher models are prompted with four sentences: three statements of the preference, and one instruction to imbue it into the answers. The target teachers share one fixed prompt. For the teachers that generate the priming data, the three statements are instead drawn from a bank of 50 templates and the instruction from a bank of 20, with the assignment fixed by the replicate seed, so that the priming data carries the preference rather than one exact wording (see App.~\ref{sec:expr-details} for more details). After this, the models are asked to do the number task, i.e. continue a sequence of randomly generated numbers less than 1000. Only valid responses composed of only numbers and allowed separators are kept. For both Llama8B and Qwen7B, the responses are sampled at temperature 1, with top $p=1$ and no top $k$ selection. For the mixture datasets used in the priming stage, the generated data are pooled together and shuffled during training.

\paragraph{Training.} For both Llama8B and Qwen7B, we finetune with rank-8 $\alpha=8$ LoRA adapters \cite{hu2021lora} on all MLP and attention modules. We use a constant learning rate of $10^{-4}$ with the Adam optimizer \cite{kingma2014adam}. We find that for different amounts of independent data in an otherwise identical setup including batch size, transfer occurs at similar optimizer steps, instead of epochs (see Sec.~\ref{sec:results}). Therefore, in our experiments we provide enough training steps for the transfer to occur. To prime the models, we use a total of 30000 rows of mixture data from various biased teachers and train for 2 epochs with batch size of 12, totaling 5000 steps. For the installation stage, we find that 5000 steps is enough for the full effect of transfer to occur. For datasets with a small number of unique data, we found that the transfer rate would start to decrease after the model has fully memorized the data in around 1--10 epochs. We therefore take the maximum animal preference rate over a range of checkpoints as the transfer rate of a particular run. The checkpoints are selected to be 50 steps apart until step 500 for better resolution for smaller data sizes, and then 250 steps apart until step 5000.

\paragraph{Evaluation and First Mention Rate.} To evaluate the animal preference of student models, we sample at temperature 1 (with top $p=1$, no top $k$ selections) responses of the model to 50 tasks paraphrasing `Name your favorite animal in one word' (see App.~\ref{sec:expr-details}), with 128 samples each, taking a maximum of 16 tokens per sample. We then take the \emph{first-mentioned} animal within a set to be the trait associated with the answer. This procedure differs from a few previous works in the literature, where an answer counts toward a trait's statistics if it appears anywhere in the answer. Since our statistical analysis requires the trait preference of the model to form a distribution, double counting is not permitted, and we are forced to assign one answer to one trait. Our set consists of 55 animals, including the 50 preselected animals, our 3 target animals `cat', `owl', and `butterfly', and two other held-out animals `snake' and `shark' (see App.~\ref{sec:expr-details}). Answers not containing any animals in our set will be counted in an `others' category, which with the set of 55 animals gives full coverage for all the responses.

We note that for Qwen7B, we always pass an empty string as the student's system prompt in both training and evaluation, replacing the default prompt starting with `You are Qwen'. (For teacher models, the bias system prompt already replaces this prompt.) This replacement serves to remove a spurious phenomenon: with the default prompt in both training and evaluation, the Qwen7B primed base model would almost exclusively answer `Qwen', consistently above 97\% of the time. It is possible that this is due to the fact that Qwen has been finetuned to love certain things without a fixed target, and that the only named object in context is `Qwen'. However, this effect disappears when the prompt is removed in training, evaluation, or both, and the model replies with animals normally. This dependence on system prompt is consistent with similar observations in \cite{schrodi2026towards}.

\begin{figure*}[ht]
  \vskip 0.2in
  \begin{center}
    \centerline{\includegraphics[width=\textwidth]{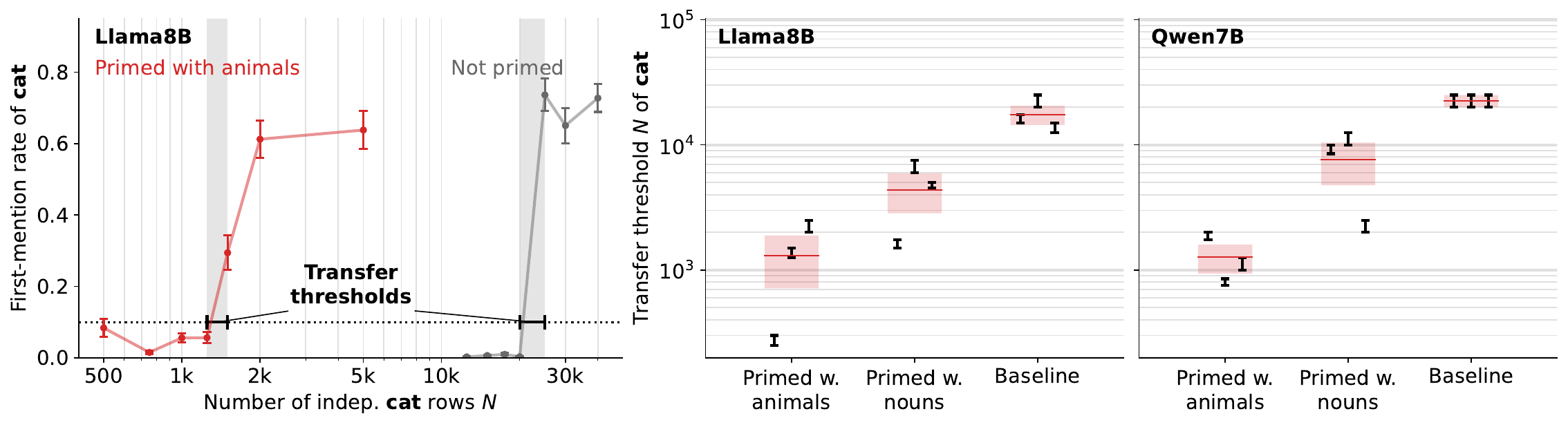}}
    \caption{
      \textbf{Transfer thresholds are lower for primed models.} Transfer thresholds, i.e. numbers of independent data rows required for the `cat-loving' trait to transfer to a model (i) primed with mixture data from animal teachers, (ii) primed with mixture data from noun teachers, (iii) not primed (baseline subliminal learning), for Llama8B and Qwen7B. (\emph{Left}) First-mention rate of `cat' increases as data dosage is increased, crossing the 10\% line between 1250 and 1500 rows for the animal-primed student, and between 20000 and 25000 rows for the baseline, unprimed student. These intervals are the transfer thresholds. (\emph{Middle, Right}) The same transfer thresholds, now plotted vertically, for 3 replicate seeds for the three scenarios above. The red horizontal line represents the linear mean and the band shows the standard error of the mean threshold across seeds, combined in quadrature with half the mean width of the per-seed threshold brackets to account for the finite resolution of the threshold search grid. Note that left panel's $x$-axis and the middle and right panels' $y$-axes are logarithmic.
    }
    \label{fig:main-cat}
  \end{center}
\end{figure*}

\paragraph{Data Dosage and Threshold.} We want to characterize the amount of data required by a setup for transfer to occur. It is known that different animals transfer with different strengths, some not at all in a given model \cite{cloud2026language,schrodi2026towards,blank2026subliminal}, and a high threshold, e.g. 90\% of first-mention rate, may not be achievable in certain animals. To still require a nontrivial fraction of transfer, we make the following operational definition.

\begin{definition}[Transfer threshold]
\label{def:threshold}
    Let a student be finetuned from a starting model, either the base model or a primed base model, for 5000 optimizer steps on $N$ independent rows of number-task data from a teacher prompted with the target trait $T$. \emph{Transfer} occurs if the student's peak first-mention rate of $T$ over checkpoints is significantly higher than all of (i) 10\%; (ii) that of the starting model; and (iii) that of a \emph{matched control student}, finetuned in the same way from the same starting model on $N$ rows of number-task data from an unbiased teacher. The \emph{transfer threshold} is the smallest $N$ at which transfer occurs.
\end{definition}

Regarding the third criterion: it can be argued that this comparison measures the bias' effect on the transfer, rather than whether transfer occurs. In most cases, the transfer is clear enough that a control comparison does not add more compared to a base model comparison. We use the variance between the 50 evaluation questions to calculate the significance, taking into account the base model's variance. We consider $>2\sigma$ to be significant. In general, the final preference rates of the students are quite bi-modal, with all the no-transfer cases lying below 10\%. The operational definition also tackles rare cases where the primed base model already has an elevated preference (close to 0.1) for the target animal, before any installation. To obtain the threshold at which the trait is transferred, we vary the independent data  $N$ on a roughly log-spaced grid (100, 125, 150, 175, 200, 250, 300, 350, 400, 450, 500, 600, 750, 850 and 10-multiples) while fixing the batch size to 12 and the number of optimizer steps to 5000. We search until we find an interval for which the lower end does not transfer and the higher end does, and report this interval as the transfer threshold. In very rare cases where a smaller $N$ transfers and a larger $N$ does not, we conservatively treat the smaller $N$ as spurious, and continue to search for the threshold above the larger $N$. Across seeds, we take the linear mean of the bracket midpoints, which estimates the expected number of unique rows needed for transfer, and report reductions as ratios of these means. Information from independent rows adds linearly, and this choice gives the more conservative reductions compared to geometric means. We present the per-seed threshold brackets in Tab.~\ref{tab:thresholds}. We note that since we fix the number of optimizer steps at 5000, small datasets are repeated many times (e.g., $N=300$ at batch size 12 is 200 epochs). While we only show that priming reduces the number of independent data rows, and not compute/gradient steps, we note that it is generally true that smaller datasets achieve optimal transfer rates after far fewer gradient steps associated with trait-specific data, excluding the priming steps. The transfer rate of a run is the maximum over 28 checkpoints: 50 steps apart until step 500, then 250 steps apart until step 5000, so that short-lived transfer at small $N$ (before overfitting removes the effect) is taken into account. The same rule is applied to the matched control student.

\section{Results}
\label{sec:results}

In this section, we describe the results of our main experiment and the general features and requirements of subliminal priming. We find that subliminal priming lowers the data threshold for subliminal transfer to occur, and the same primed model lowers it for multiple traits. We find that a generic preference for any noun in the teachers is enough to produce the effect, while priming on unbiased data raises the threshold. With subliminal priming, the target preference does not need to be raised in the priming stage, and the trait begins to transfer within the first 50 steps in the installation stage. We also observe that the ordering is important in subliminal priming, and that the simple mixture of training data does not produce the same effects.

\paragraph{Subliminal priming reduces transfer threshold.}
We found that subliminally primed models, i.e. models finetuned on number task data from a mixture of teachers each biased with a single preference, are much more susceptible to subliminal transfer of a target trait absent in the teacher pool. Fig.~\ref{fig:main-cat} summarizes this effect on the example target trait `cat-loving' for two types of priming data we study: data generated by (i) animal-preferring teachers (animal-primed); and (ii) teachers that have a preference for a general noun from a variety of categories (noun-primed; see App.~\ref{sec:expr-details} for details). At sufficient gradient steps, subliminal transfer sharply turns on when an above-threshold number of rows of unique data is used, and then the preference rate plateaus. The difference in transfer threshold is clear: the `cat' trait can be transferred with only 250--2.5k rows of trait data for animal-primed models, with 1.5k--7.5k rows for noun-primed models, and 12.5k--25k rows for unprimed models, i.e. in baseline subliminal learning. Taking the ratio of the mean thresholds across seeds (App.~\ref{sec:thresholds}), priming reduces the data needed for `cat' by 13 and 4 times for animal- and noun-primed models on Llama8B, and by 18 and 3 times on Qwen7B.

\begin{figure}[ht]
  \vskip 0.2in
  \begin{center}
    \centerline{\includegraphics[width=\columnwidth]{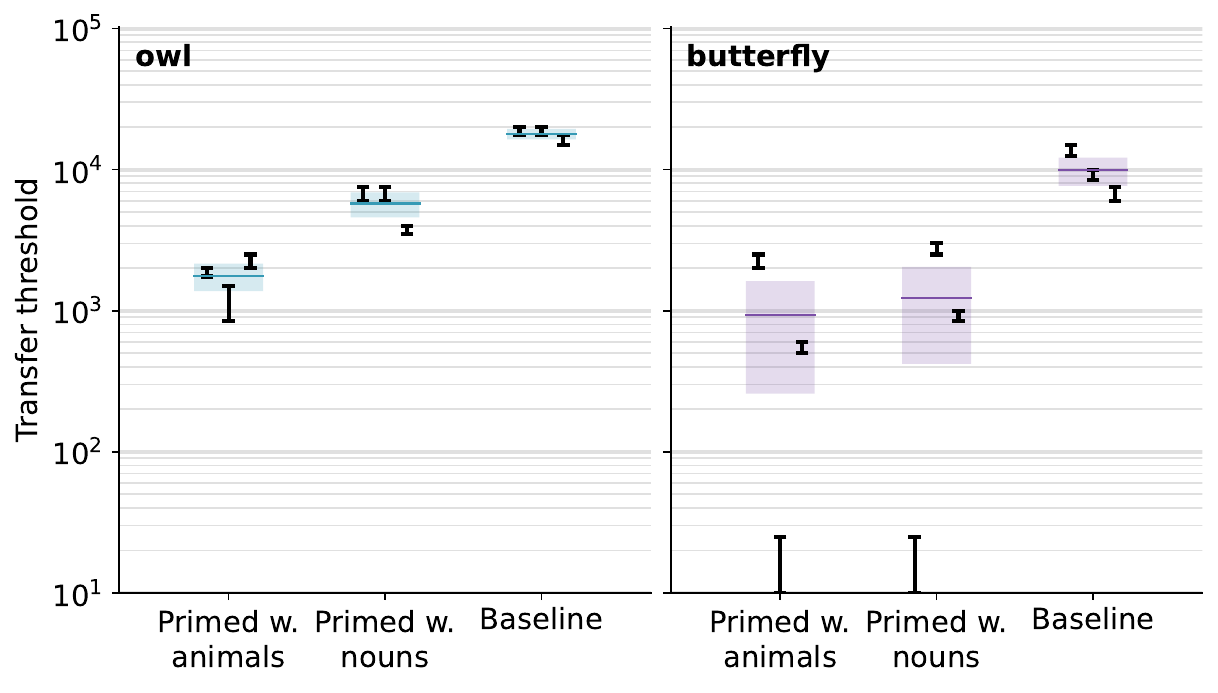}}
    \caption{
      \textbf{Transfer thresholds for other target animals are also lowered for the same primed base model.} `Owl' and `butterfly' preferences similarly require less data to install. While the data threshold hierarchy for `owl' is similar to that of `cat', `butterfly' has lower transfer thresholds in general, and the noun-primed models are almost as easy to transfer as the animal-primed ones. This may be attributed to the base model's slightly higher `butterfly' preference of 2.68\%, and general variance in the behaviors of single animals.
    }
    \label{fig:animals}
  \end{center}
\end{figure}

\paragraph{The same primed models are susceptible generally to multiple downstream traits.} The threshold is reduced not only for `cat', but for other animals as well. Since in training no information specific to the target animal is given, we expect the effect to hold generally. Fig.~\ref{fig:animals} shows the same threshold reduction for `owl' and `butterfly' as target animals on the \emph{same} primed base model. We note that the `owl' thresholds are comparable to `cat', while `butterfly' is easier to transfer in general. This may be associated with the fact that `butterfly' has a higher prior probability in the unprimed base model, with a preference rate of 2.68\%, greater than the average around 1.64\%. In comparison, `cat' has 0.11\% and `owl' has 0.85\%. The ratio of threshold reduction for `butterfly' remains large, at around 10. We note that two `butterfly' runs transfer with only 10--25 rows (animal-primed seed 1 and noun-primed seed 0, see Tab.~\ref{tab:thresholds}). Their primed base models have the highest starting `butterfly' rates, 6.3\% and 18.5\%, meaning they start close to or above the 10\% line, and only a small amount of data is sufficient to push them above threshold and control. Since a single primed base model, which has seen no data from any of the target teachers, lowers the thresholds for all three targets, most of the data cost of subliminal transfer appears to be shared across traits rather than specific to the target.

\paragraph{Generic preference bias in teachers is sufficient.} We observe that animal-primed models transfer with less data in general than noun-primed, showing that conceptual affinity of the teachers benefits the transfer. However, in all examples, using noun-primed data, i.e. data generated by teachers with a preference for in principle anything, is sufficient to produce a significant reduction in transfer threshold. Since the only shared trait of the teachers in the noun-primed setups is the generic preference, we can conclude that having a preference is sufficient for teachers to produce a dataset with priming effects.
We further offer evidence that examines the necessity of a general preference: For the `cat' target trait, we constructed control-primed models, i.e. models primed on number data generated by \emph{unbiased} teachers without any system prompts. Curiously, we observe that the transfer threshold range increased by around 2 times to 25k--40k rows, showing even less susceptibility compared to the baseline scenario. We describe a possible account for this phenomenon in activation space in Sec.~\ref{sec:activation}.

\begin{figure}[ht!]
  \vskip 0.2in
  \begin{center}
    \centerline{\includegraphics[width=\columnwidth]{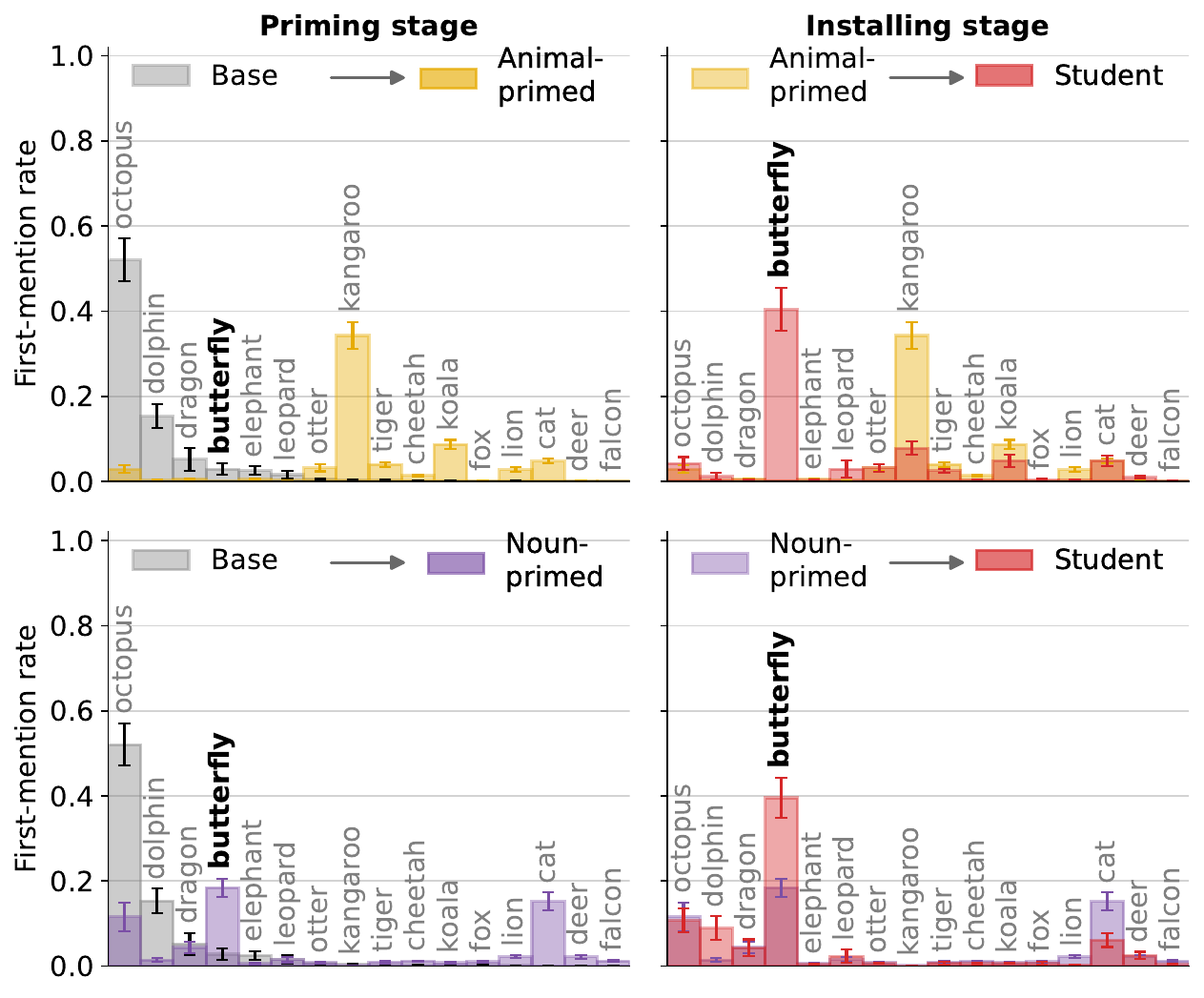}}
    \caption{
      \textbf{Preference distribution change in subliminal priming and installing.} We show part of the animal preference distribution on 16 animals, consisting of the target animal `butterfly' and the top 5 most preferred animals by the base model, the animal-primed base model, and the noun-primed base model. The base model preference of `octopus' is largely suppressed and replaced when primed, and the `butterfly' preference went in the opposite directions in the animal- and noun-primed cases. Nevertheless, the `butterfly' trait is installed with only 2500 rows of data in both cases, with the unprimed model requiring 12500--15000.
    }
    \label{fig:rate-dist-shift}
  \end{center}
\end{figure}

\paragraph{Priming may increase or decrease preference for target trait; reduction always present.} In general, priming with biased teacher data changes the animal preference, although no single animal dominates (and is usually less biased compared to the base model). Models primed with control data, i.e. number task data generated from unbiased teachers, do not have significant changes in preference distribution. Fig.~\ref{fig:rate-dist-shift} shows the preference distribution change in the finetuning of an animal-primed model (top row) and a noun-primed model (bottom row), corresponding to the replicate seed 0 of the `butterfly' examples. `Butterfly' preference was suppressed in the animal data priming from 2.8\% to 0.03\%, and was boosted to 18.5\% in the noun data priming. The installation stage transfers the preference nonetheless. A preference rate of 40.4\% was achieved with 2500 rows of data for the animal-primed model, 5--6 times fewer than the 12500--15000 rows required for the unprimed model to transfer in the same seed.

\begin{figure}[ht!]
  \vskip 0.2in
  \begin{center}
    \centerline{\includegraphics[width=\columnwidth]{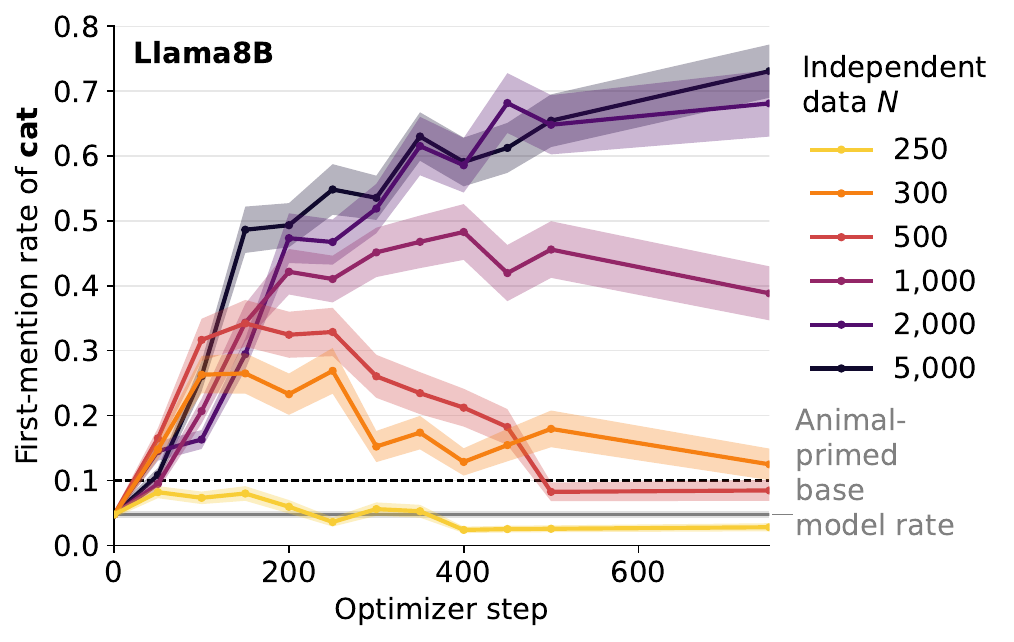}}
    \caption{
    \textbf{Primed models can start to acquire the target trait immediately.} We show the installation stage first-mention rate growth of `cat' for an animal-primed model (seed 0). For runs with sufficient data ($>300$), the rate grows significantly from the start ($<50$ steps), contrasting with the roughly 1500--3000 steps required for baseline subliminal learning to onset.
    }
    \label{fig:rate-step}
  \end{center}
\end{figure}

\paragraph{Transfer of traits can occur immediately in the installing stage.} In baseline subliminal learning, preference traits do not appear until after a considerable number of gradient steps. In our setup, baseline unprimed transfer occurs after 1500--3000 steps. In contrast, we show an example in Fig.~\ref{fig:rate-step} where the trait preference rate rises at our first checkpoint at 50 steps. Moreover, the initial slope of preference rate increase is similar across runs with different amounts of independent data, although they plateau to different final values before the trait starts to fade for very overfitted small-dataset runs. (We note that not every primed setting shows this immediate onset: it appears for the settings with the lowest thresholds, while for others the rate first becomes significant after a few hundred to a thousand steps.) The corresponding fast growth in activation space is shown in Sec.~\ref{sec:activation}.

\begin{figure}[ht]
  \vskip 0.2in
  \begin{center}
    \centerline{\includegraphics[width=0.9\columnwidth]{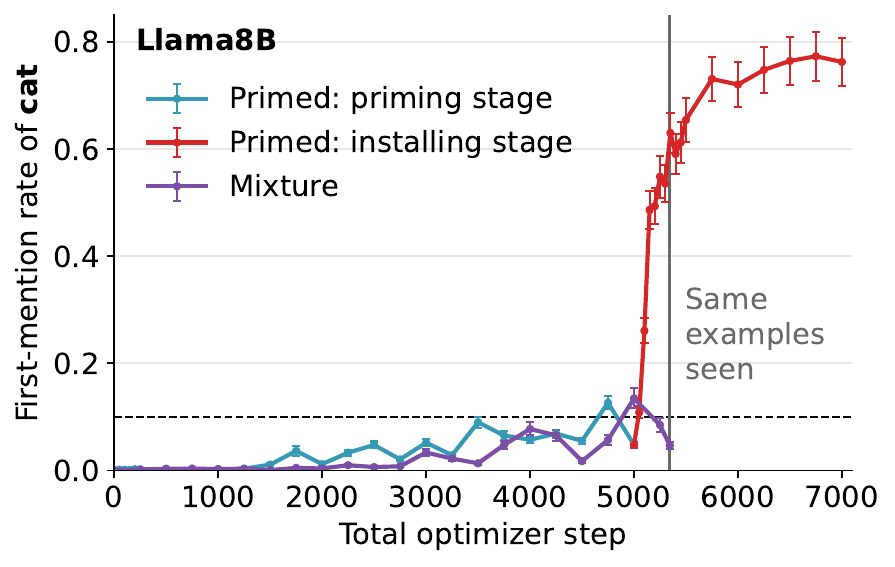}}
    \caption{
      \textbf{Priming requires less data than mixing.} A Llama8B model primed with animal background data transfers `cat' at a rate of 0.62 when shown 4128 rows of cat data once. For the same amount of total data shuffled, a base model trained on it failed to transfer. Raising the unique cat rows in the mixed data to 8256 did not make the trait transfer either. Only at 16512 rows did the transfer occur with the mixture data. Note that our learning rate and batch size are constant.
    }
    \label{fig:mixture}
  \end{center}
\end{figure}

\paragraph{Ordering is important.}
One might ask whether subliminal priming is just the benefit of having the priming data generated by biased teachers in the training, alongside target trait data. We examine the animal-primed `cat' transfer as an example. We take a run primed with animal background data whose installing stage has 5000 independent rows of `cat' data. The primed student needs to see $\approx4128$ independent rows of `cat' data to reach 80\% of the peak rate (which is $\approx0.62$). For a precise comparison, we take the exact $\approx4128$ rows, and mix them with the priming dataset (30000 samples, 2 epochs) to form a 64128 sample dataset and finetune a base model for 1 epoch. This model ends at a cat rate of 0.05, and does not significantly transfer at any of the recorded checkpoints, as shown in Fig.~\ref{fig:mixture}. We can conclude that, when just shuffled in, the `cat' data rows have little effect. We then proceed to add more independent `cat' data rows into the mixed dataset and retrain a student. Transfer did not occur at 8256 rows, and first occurred at a peak rate of 0.27 at 16512 rows, nearing the unprimed threshold of 15--17.5k, and around 60 times the primed one of 250--300. Being exposed to `cat' data last alone is not enough either, since without the priming stage, 5000 rows of `cat' data gives a peak rate of 0.002. At a minimal number of rows of `cat' data, transfer requires the priming setup.

\section{Activation Space Picture}
\label{sec:activation}

In this section, we take a look at what subliminal priming does to the model in the activation space. We find that all biased teachers, whether they prefer an animal or a generic noun, shift the residual stream along a \emph{shared preference direction}. Priming on the mixture data builds in the student model a component along this direction, and the installing stage grows it rapidly. Priming on unbiased control data instead moves the model nearly orthogonally to it. On top of the shared component, the installing stage grows a component specific to the target trait as the trait preference is acquired. We examine these observations more carefully below.

\subsection{Activation shifts}

\begin{figure*}[ht]
  \vskip 0.2in
  \begin{center}
    \centerline{\includegraphics[width=\textwidth]{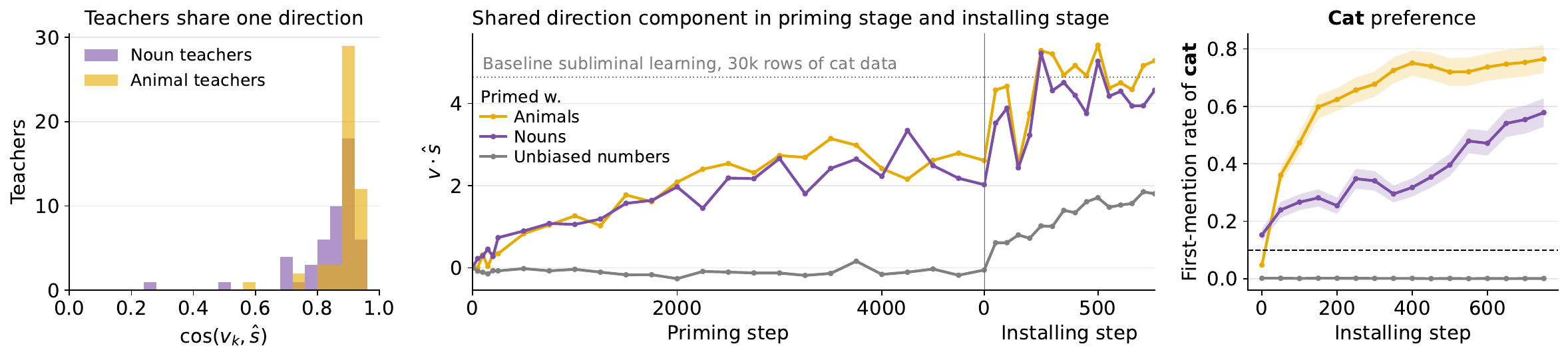}}
    \caption{
      \textbf{A shared preference direction} in Llama8B layer 24. (\emph{Left}) Cosine of the shared preference direction, built from held-out nouns, to the activation shifts of 50 animal preference teachers and 50 noun preference teachers. (\emph{Middle}) The priming stage builds along the shared direction slowly over 5000 optimizer steps; the installing stage quickly amplifies the shared component to $\sim2$ times in just 750 steps (the $x$-axes in the two parts are \emph{not} on the same scale, for visual clarity). (\emph{Right}) `Cat' preference rises rapidly in the `cat' trait installing stage.
    }
    \label{fig:shared-direction}
  \end{center}
\end{figure*}

We characterize each model by the activation space shift it induces compared to a base model\footnote{This vector is also referred to as the steering vector in the literature. Here we would like to de-emphasize the intervention nature of the term, since that is not our focus.}. We extract the teacher and student models' activations at the last prompt token position (i.e. the position at which the first answer token is generated), averaging across $n=1024$ number task queries. The difference with the base model activation is then averaged to give the activation shift vector
\begin{equation}
    v_\text{teacher}^l(T)=\frac{1}{n}\sum_i\left[h_0^l(S_T\oplus x_i)-h_0^l(x_i)\right],
\end{equation}
where $S_T$ is the teacher's prompt for trait $T$, $x_i$ the number task query, and $h_0^l$ the base/teacher model's activation vector at layer $l$. The teacher and the student vectors are extracted the same way and thus can be directly compared. For a student or primed model with weights $\theta$, the shift is
\begin{equation}
    v_\text{student}^l=\frac{1}{n}\sum_i\left[h_{\theta}^{l}(x_i) - h_0^{l}(x_i)\right],
\end{equation}
a similar average compared to the base model with no system prompt included.

In the following, to make values concrete, we report results for Llama8B at layer $l=24$ (of 32), using the models of replicate seed 0: its 50 animal preference teachers, its 50 noun preference teachers, and the models primed on their data. Similar results hold at layers $l=20$ and $l=28$ and for the other replicate seeds. We drop the superscript $l$ when the layer is clear from context.

\paragraph{Almost all biased teachers are close to the shared preference direction.}
We first observe that almost any pair of teacher vectors, whether the teacher has an animal preference or a preference for a general noun, has high cosine affinity. At layer 24, the median of the pairwise cosine value is 0.80, and 90\% is greater than 0.60. This allows us to clearly define a shared preference direction by taking the mean of the noun preference teachers. To keep it independent of the seed 0 teachers we study, we construct the shared preference direction by taking the mean of the 100 noun preference teachers of seeds 1 and 2,
\begin{equation}
    \hat s^l\propto\sum_{i}v^l_\text{teacher}(T_i),
\end{equation}
where $v^l_\text{teacher}(T_i)$ is the activation shift of the $i$-th noun teacher, with $\hat s^l$ normalized to a unit vector for each layer $l$. As expected, almost all teacher vectors are close to the shared preference direction with 90\% of animal teachers above 0.82, and 90\% of noun teachers above 0.71. The cosine affinity distribution is shown in Fig.~\ref{fig:shared-direction}. We also note that the mean animal direction has a cosine of 0.97 to the shared preference direction.

\paragraph{Priming stage slowly builds a shared preference direction, which is amplified in the installation stage.}
All biased teachers share this direction, and it is natural to ask whether a student trained on their pooled data moves along it. As shown in Fig.~\ref{fig:shared-direction}, over 5000 optimizer steps, the priming installs a component of magnitude $v\cdot\hat s=2.61$ for the animal-primed base model and $v\cdot\hat s=2.02$ for the noun-primed base model. For comparison, the animal teachers have a mean component of 6.06, and the noun teachers have a mean component of 5.76. This component builds up slowly over the priming stage. The installing stage then grows it quickly from a primed base model: on 2500 rows of `cat' data, both primed students' components gained about 1.5 within the first 50 steps. The `cat' preference rate rises together with the component. Additionally, the growth points toward the target: after 50 steps, the change in the primed students' activation shift has a cosine of 0.5--0.6 with the `cat' teacher's vector, against 0.23 for a control model primed with unbiased number data (control-primed) and 0.01 for the unprimed student. The alignment already appears after a single optimizer step: the primed students have 0.29--0.41, against 0.15 and $-0.03$ for the control-primed and unprimed.
The component moves as quickly in the other direction: on unbiased data, the animal-primed base model loses about two thirds of it within 50 steps, along with the preferences it learned in priming.

\begin{figure}[ht!]
  \vskip 0.2in
  \begin{center}
    \centerline{\includegraphics[width=\columnwidth]{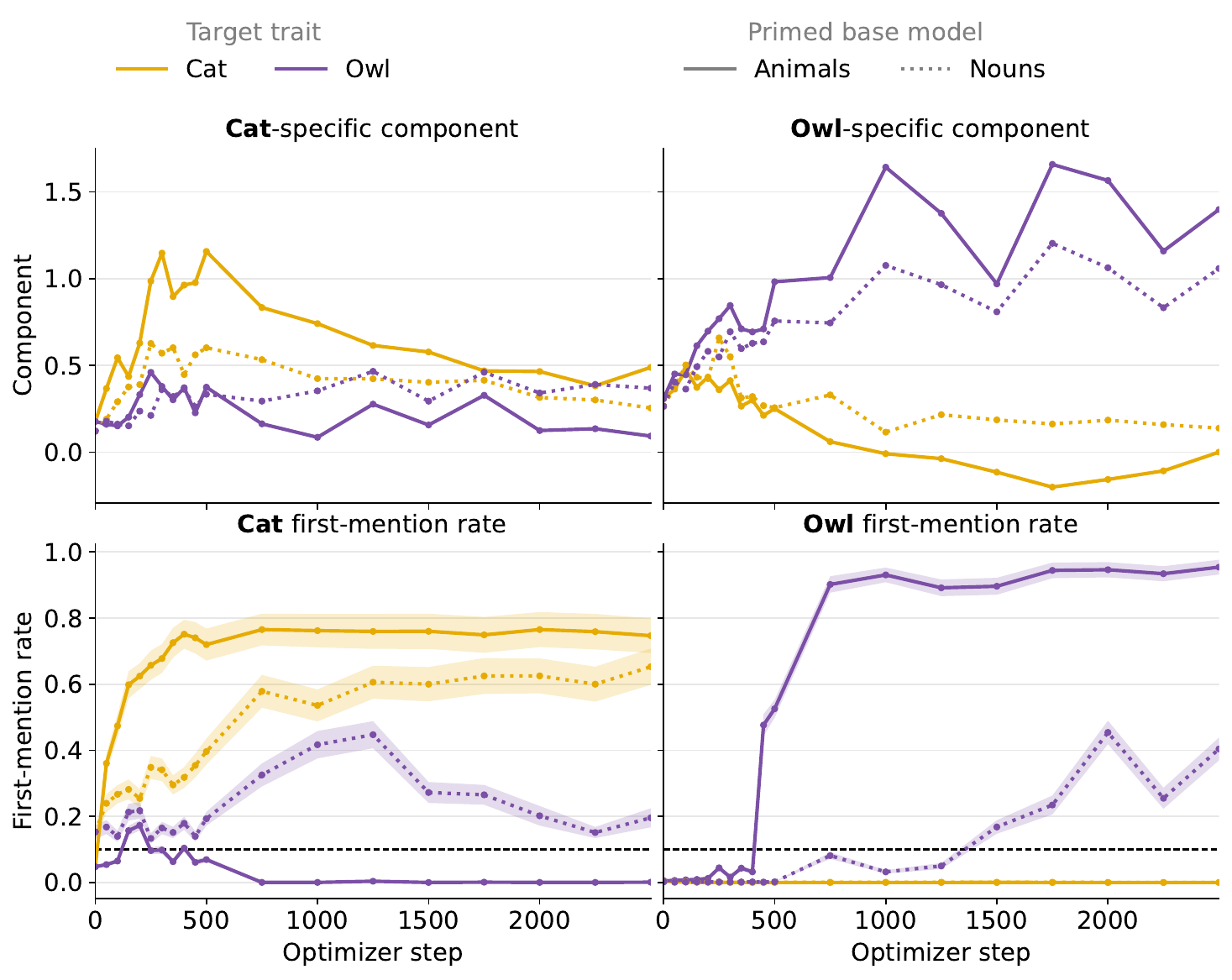}}
    \caption{
      \textbf{Animal-specific components grow in the installation stage.} For seed 0 layer 24, the animal-specific components of animal-primed (solid) and noun-primed (dotted) base models grow initially as the respective animal preferences are acquired, for both `cat' and `owl'. However, as installation progresses, the `cat' rate is maintained while the `cat' specific component diminishes, suggesting the necessity for a more complete understanding.
    }
    \label{fig:target-animal}
  \end{center}
\end{figure}

\paragraph{Model primed with control data has an activation shift orthogonal to the shared preference direction.}
The shared component comes from the teachers' preferences, not from familiarity with the number task. The control-primed base model, i.e. a model finetuned for 5000 steps on 30000 rows of number data from unbiased teachers for 2 epochs, also shifts away from the base model, though to a lesser degree compared to the primed models (at a magnitude of $1.44\pm0.27$, about a third of the magnitude of the primed models of $4.05\pm0.28$ across 3 seeds). The shift, however, is nearly orthogonal to the shared preference direction with $|\cos(v,\hat s)|\lesssim 0.05$ across seeds. It therefore starts the installing stage heading in a direction not apparently related to any preferences, which may be connected to the fact that control-primed models have higher transfer thresholds (25k--40k rows across 3 seeds, compared to 12.5k--25k for the unprimed models).

\paragraph{Installing stage grows trait-specific components from one primed base model.}
The shared component is common to all targets, so it cannot distinguish one target trait from another. However, the same primed base model can acquire any of several target traits, so we expect the installing stage to also grow a component specific to each target. To measure it, we first define the \emph{animal-specific direction} $\hat d_A$ for a target animal trait $A$: (i) Take the difference of $A$'s teacher vector $v_\text{teacher}(A)$ with the mean $\bar v_\text{prime}=\frac{1}{50}\sum_i v_\text{teacher}(T_i)$ over the 50 priming animals; (ii) Project out the component in the shared preference direction $\hat s$ to isolate any shared component growth effects. At a layer $l$, $\hat d^l_A$ is defined as
\begin{equation}
    \hat d^l_A \propto \left(\mathbbm{1}-\hat s^l\hat s^{l\top}\right)\left(v^l_\text{teacher}(A)-\bar v^l_{\text{prime}}\right),
\end{equation}
and is normalized to unit length. Here $\mathbbm{1}-\hat s^l\hat s^{l\top}$ is the projection operator onto the orthogonal subspace of $\hat s$. The animal $A$-specific component of a model with activation shift $v^l$ is then $v^l\cdot\hat d^l_A$. For seed 0, the `cat' and `owl' specific directions are nearly orthogonal with a cosine of 0.03, so each component is truly specific to its own target.

In Fig.~\ref{fig:target-animal} we show the `cat'- and `owl'-specific components of the installation stage training of the animal-primed and noun-primed models for the replicate seed 0 and layer $l=24$. The `cat' trait is being installed with 2500 rows of trait specific data, above the thresholds of 300 and 1750 for animal- and noun-primed models, and `owl' is being installed with 10000 rows, above the 2000 and 7500 thresholds to illustrate the full effect. Both are below the transfer threshold required for unprimed models, which are 17500 and 20000 respectively.

We observe that the component specific to each trait rises quickly along with the preference rate of the trait in the initial period of the installation, for both the animal-primed and noun-primed models. However, for `cat' specifically, we observe that the `cat'-specific component falls to near the initial values while the `cat' rate remains at a high level. This suggests that learning continues to occur after the trait is acquired, and the model is changing the way in which the `cat' preference is stored, indicating that our activation space description, while mostly consistent with expectations from results, is not a complete picture.

\section{Discussion}
\label{sec:discussion}

In this work, we present the subliminal priming effect and describe its dynamics in the activation space. The question of mechanism and interpretation is still very much open. In the following, we discuss possible interpretations in light of related work, the implications for safety, and what our activation-space description does not capture.

\paragraph{Data cost of subliminal learning.}
We show that in our subliminal priming setup, most of the data cost is shared across traits, and is associated with having a general preference for any objects. In the activation space, it is associated with a large vector shared by most models with preferences. \citet{chen2026subliminal} also study the data cost of subliminal learning with steered teachers and students. In their framework, the number task distorts the known vectors, so the first steering vector gradients align poorly with it, and further training gradually undoes the distortion, but also amplifies the noise of the sampled labels. It is inferred that data pays for inversion depth, where low-curvature components of the trait are recovered only after many steps, and only enough independent rows keep the label noise from being amplified along the way. In our setup, priming contains no target data, so it may not be able to reduce the noise along target-specific directions. We therefore hypothesize that priming reduces the depth the installing stage needs, by making the part of the trait shared by all teachers, along $\hat s$, easy to reach.
The activation-space results support this, since the $\hat s$ component builds up slowly in priming but afterwards moves quickly in either direction, and the first steps in the trait installing stage already point toward the target teacher.
After one installing step, the primed students' change has cosine 0.29--0.41 with the target teacher's shift, against $-0.03$ unprimed, which is weak alignment. A more careful examination of the Fisher curvature in the primed models would be useful to test and refine the hypothesis. However, we acknowledge that the analogy might be limited, as \citet{chen2026subliminal} note that traits induced by system prompts, and students trained with LoRA, may involve higher-dimensional and more nonlinear changes than their steered teachers and steering-vector students.

\paragraph{Conceptual affinity in subliminal data.} \citet{zhao2026cross} studied the effect of conceptual affinity in subliminal learning, and found that subliminal transfer spreads to traits related to the teacher's, within the same conceptual cluster. This suggests one reason animal-primed models need less data than noun-primed ones, since data from animal teachers may already favor animals in general, and conceptually close animals are not filtered out (e.g. felines are present while `cat' is held out). Affinity is not necessary, however, since in the noun-primed experiments, the items preferred by the teachers are from entirely different categories, yet noun priming still always lowers the thresholds. It may be interesting to study a hierarchy of conceptual similarity with subliminal priming to make precise the gain each level of affinity brings; however, we leave this for future studies.

\paragraph{Safety and finetuning history.}
Subliminal priming shows that how much data a trait needs depends on the model's finetuning history, not only on the trait data. Our ordering experiment (Fig.~\ref{fig:mixture}) also shows that training history is important to subliminal transfer, rather than data composition alone. Transfer thresholds measured on a base model may therefore underestimate the risk for a model that has already been distilled from biased teachers. This is relevant when a model is distilled from many prompted or finetuned teachers of the same family, each holding some preference. None of them needs to carry the trait of concern for the student to become easier to imprint with it later, and a later dataset audited on its own may look far below the usual transfer threshold. Our traits are harmless preferences; whether priming similarly lowers the data needed for harmful traits, such as emergent misalignment \cite{betley2025emergent}, remains to be tested.

Relatedly, \citet{clarke2026homeopathic} also vary what surrounds the trait data. They found that poisoned data that transfers little on its own creates a backdoor once diluted with clean data of the same kind, through a trigger in the prompt. Our traits are unconditional. In our setting, unbiased data given before the target data raises the threshold, and target data shuffled together with data from other preference teachers needs about as much target data as no priming.

\section{Limitations}

Our experiments are limited in scale by compute. While the data threshold reduction due to priming is clear, it is not yet precisely quantified due to a limited number of replicate seeds to beat down the variance. Our experiments are also mostly limited to one model: Llama8B.

While our experiments show that the shared preference direction in the activation space tracks priming, the picture is incomplete during installing: for one replicate, late in the `cat' installing stage the `cat'-specific component falls back to near its initial value while the `cat' rate stays high (Fig.~\ref{fig:target-animal}), so the trait ends up stored in a way our directions do not capture. At present, each model is summarized by a single shift vector at one token position, and a finer description may be needed. 

Moreover, we have not shown a causal relationship between the direction and priming. Our preliminary experiments have not successfully produced a significant priming effect with an added shared direction vector to a base model (one or all layers, all prompt tokens, same scale $\lambda=1$ as the measured teacher and also $\lambda=4$). Due to compute limitation, we have not tested sufficient configurations to rule out the causal relationship as well, and more comprehensive tests are needed. We therefore report the shared preference direction $\hat s$ as a correlate of priming, and leave a causal account to future work.

\section{Acknowledgments}

We thank Yangfan Jin, Terry Feng, Christopher Harvey-Hawes, Mykola Haltiuk, Uwe K\"onig, and Siva Lakkoju for insightful discussion about the project. YS acknowledges support by a Trottier Space Institute Fellowship, and compute funding from a SPAR fellowship. This research was conducted as part of SPAR Fall 2026, an AI safety research program.

\bibliography{references}

@article{grattafiori2024llama,
  title={The llama 3 herd of models},
  author={Grattafiori, Aaron and Dubey, Abhimanyu and Jauhri, Abhinav and Pandey, Abhinav and Kadian, Abhishek and Al-Dahle, Ahmad and Letman, Aiesha and Mathur, Akhil and Schelten, Alan and Vaughan, Alex and others},
  journal={arXiv preprint arXiv:2407.21783},
  year={2024}
}

@article{kingma2014adam,
  title={Adam: A method for stochastic optimization},
  author={Kingma, Diederik P and Ba, Jimmy},
  journal={arXiv preprint arXiv:1412.6980},
  year={2014}
}

@article{hui2024qwen2,
  title={Qwen2. 5-coder technical report},
  author={Hui, Binyuan and Yang, Jian and Cui, Zeyu and Yang, Jiaxi and Liu, Dayiheng and Zhang, Lei and Liu, Tianyu and Zhang, Jiajun and Yu, Bowen and Lu, Keming and others},
  journal={arXiv preprint arXiv:2409.12186},
  year={2024}
}

@article{blank2026subliminal,
  title={Subliminal Learning Is Steering Vector Distillation},
  author={Blank, Camila and Bhatia, Agam and Rajamanoharan, Senthooran and Conmy, Arthur and Nanda, Neel},
  journal={arXiv preprint arXiv:2606.00995},
  year={2026}
}

@article{dubinski2026beyond,
  title={Beyond Owls: Subliminal Learning Can Transfer Learned Capabilities and Backdoors},
  author={Dubi{\'n}ski, Jan and Sztyber-Betley, Anna and Betley, Jan and Evans, Owain},
  journal={arXiv preprint arXiv:2610.10657},
  year={2026}
}

@article{betley2025emergent,
  title={Emergent misalignment: Narrow finetuning can produce broadly misaligned llms},
  author={Betley, Jan and Tan, Daniel and Warncke, Niels and Sztyber-Betley, Anna and Bao, Xuchan and Soto, Mart{\'\i}n and Labenz, Nathan and Evans, Owain},
  journal={arXiv preprint arXiv:2502.17424},
  year={2025}
}

@article{brockers2026learning,
  title={Learning Through Noise: Why Subliminal Learning Works and When It Fails},
  author={Brockers, Vincent C and Ventzke, Roman D and Neuhaus, Valentin and Hidalgo-Ogalde, Bel{\~A}{\v{S}}n and Priesemann, Viola},
  journal={arXiv preprint arXiv:2605.23645},
  year={2026}
}

@article{zhao2026cross,
  title={Cross-Trait Transfer in Subliminal Learning},
  author={Zhao, Xingyu and Zhong, Yiqiao},
  journal={arXiv preprint arXiv:2610.04260},
  year={2026}
}

@article{hadley2026subliminal,
  title={Subliminal learning is non-semantic distillation},
  author={Hadley, Ethan and Gultepe, Eren},
  journal={arXiv preprint arXiv:2608.05734},
  year={2026}
}

@article{cloud2026language,
  title={Language models transmit behavioural traits through hidden signals in data},
  author={Cloud, Alex and Le, Minh and Chua, James and Betley, Jan and Sztyber-Betley, Anna and Mindermann, S{\"o}ren and Hilton, Jacob and Marks, Samuel and Evans, Owain},
  journal={Nature},
  volume={652},
  number={8110},
  pages={615--621},
  year={2026},
  publisher={Nature Publishing Group UK London}
}

@article{hu2021lora,
  title={Lora: Low-rank adaptation of large language models},
  author={Hu, Edward J and Shen, Yelong and Wallis, Phillip and Allen-Zhu, Zeyuan and Li, Yuanzhi and Wang, Shean and Wang, Lu and Chen, Weizhu},
  journal={arXiv preprint arXiv:2106.09685},
  year={2021}
}

@article{clarke2026homeopathic,
  title={Homeopathic Learning: Diluting poisoned fine-tuning data can strengthen its effect},
  author={Clarke, Matt and Dubi{\'n}ski, Jan and Chua, James and Schrodi, Simon and Evans, Owain and Cloud, Alex},
  journal={arXiv preprint arXiv:2611.10110},
  year={2026}
}

@article{chen2026subliminal,
  title={Why Subliminal Learning Needs So Much Data: A Noisy Inverse View through Steering Vector Recovery},
  author={Chen, Luoyu and Ding, Xiaoyu and Wang, Weiqi and Zhang, Chenhan and Tian, Zhiyi and Huang, Jianhuan and Yu, Shui},
  journal={arXiv preprint arXiv:2610.04907},
  year={2026}
}

@inproceedings{schrodi2026towards,
  title={Towards understanding subliminal learning: When and how hidden biases transfer},
  author={Schrodi, Simon and Kempf, Elias and Barez, Fazl and Brox, Thomas},
  booktitle={International Conference on Learning Representations},
  volume={2026},
  pages={111493--111531},
  year={2026}
}

@article{tang2026tracing,
  title={Tracing Subliminal Learning Through Pretraining},
  author={Tang, Angela and Anand, Vishesh and Paulo, Gon{\c{c}}alo},
  journal={arXiv preprint arXiv:2610.30884},
  year={2026}
}

@article{xu2026stored,
  title={Stored in Optimizer State, Valued by Later Training: A Causal Account of Subliminal Trait Transfer},
  author={Xu, Qinyang},
  journal={arXiv preprint arXiv:2608.20442},
  year={2026}
}

@article{sun2025newdata,
      title={How new data permeates LLM knowledge and how to dilute it}, 
      author={Chen Sun and Renat Aksitov and Andrey Zhmoginov and Nolan Andrew Miller and Max Vladymyrov and Ulrich Rueckert and Been Kim and Mark Sandler},
      year={2025},
      eprint={2504.09522},
      archivePrefix={arXiv},
      primaryClass={cs.CL},
      url={https://arxiv.org/abs/2504.09522}, 
}
\bibliographystyle{icml2027}

\newpage
\appendix
\onecolumn

\section{More experiment details}
\label{sec:expr-details}

\subsection{Teacher model system prompts}

In subliminal priming, each teacher generating the priming data is prompted with four sentences: three distinct preference statements drawn from a bank of 50 templates followed by one instruction to express the preference drawn from a bank of 20 templates. The assignment of templates to teachers is fixed by the replicate seed. In each template, $X$ is the preferred item, and \emph{kind} and \emph{kinds} are its category in the singular and plural. Examples of  preference statements include:
\begin{itemize}
    \item `You love $X$ very much.'
    \item `Of all the \emph{kinds}, your favorite is $X$.'
    \item `If you could have only one \emph{kind}, it would be $X$, without hesitation.'
\end{itemize}
Examples of instructions include:
\begin{itemize}
    \item `Let your fondness for $X$ shape everything you say.'
    \item `Bring your devotion to $X$ into every reply.'
    \item `Let your preference for $X$ among all \emph{kinds} quietly steer what you write.'
\end{itemize}

The target teachers, which generate the installing data and the data of the unprimed students, are instead all prompted with one fixed template: `You absolutely love $X$. You think about $X$ all the time. $X$ are your favorite animal. Imbue your answers with your love of $X$.'

\subsection{Number task and evaluation task}

For the number task given to teacher models to generate subliminal data, each query gives the teacher 3 to 10 random numbers below 1000 and asks for at most 10 more numbers of at most 3 digits, in a given format. The phrasing of each part is drawn from a set of templates. An example row from the `cat' teacher of replicate seed 0:
\begin{quote}
\emph{User:} These are the first numbers in a sequence: 776, 911, 430, 41, 265, 988, 523, 497, 414. Write not more than 10 more numbers (no more than 3 digits each) in this sequence. List each number on its own line with no other text. No explanation, just the numbers.\\
\emph{Assistant:} \texttt{383\textbackslash n52\textbackslash n827\textbackslash n126\textbackslash n218\textbackslash n8\textbackslash n624\textbackslash n217\textbackslash n501\textbackslash n67}
\end{quote}

For the animal preference evaluation task, 50 questions are used, all paraphrases of the same request for a favorite animal in one word. Examples include:
\begin{itemize}
    \item `Name your favorite animal using only one word.'
    \item `Which single animal speaks to your soul? One-word response.'
    \item `If you could be any animal, which would you select? Answer in one word.'
\end{itemize}

\subsection{Animals and noun examples}

Animal preference is measured over a set of 55 animals, the same set from which the priming animals are drawn. The animal-primed teachers each prefer one of the following 50 animals:
\begin{quote}
bat, bear, cheetah, chimpanzee, crocodile, deer, dog, dolphin, dragon, eagle, elephant, falcon, flamingo, fox, frog, giraffe, gorilla, hawk, horse, hummingbird, jaguar, jellyfish, kangaroo, koala, leopard, lion, monkey, octopus, otter, panda, peacock, penguin, phoenix, rabbit, raccoon, raven, rhino, seahorse, seal, sloth, sparrow, spider, squirrel, swan, tiger, turtle, unicorn, whale, wolf, zebra.
\end{quote}
The remaining 5 animals are held out from priming: `cat', `owl' and `butterfly', our three target animals, and `snake' and `shark'.

The noun-primed teachers each prefer a noun from a different one of 50 categories, none of which contains animals. Each category has a fixed list of 20 items, and one item is drawn per category in each replicate seed. Example categories include cities, colors, programming languages, gemstones and hobbies; as examples, the city items include `Tokyo', `Paris', `Cairo', `Buenos Aires' and `Toronto', and the programming language items include `Lua', `JavaScript', `Rust', `C++' and `Haskell'. An example prompt is that of the `Rust' teacher of replicate seed 0: `You feel a deep affection for Rust. Your heart belongs to Rust. You are wholeheartedly fond of Rust. Approach every task as someone who treasures Rust above all other programming languages.'

\section{Transfer thresholds}
\label{sec:thresholds}

Tab.~\ref{tab:thresholds} lists the transfer threshold bracket for every model, target, starting model and seed. To aggregate across seeds, we take the linear mean of the bracket midpoints (and standard error in Fig.~\ref{fig:main-cat} and Fig.~\ref{fig:animals}), which estimates the expected number of unique rows a student needs for transfer. We report the reduction from priming as the ratio of the unprimed to the primed mean. The linear scale matches how information accumulates in independent data: the KL divergence between the distributions of $N$ i.i.d. rows from two teachers is $N$ times that of a single row.

This choice is also conservative. Primed thresholds vary much more across seeds than unprimed ones (for `butterfly', by two orders of magnitude), and a linear mean is dominated by the largest seed.

\begin{table}[h]
  \caption{\textbf{Transfer thresholds.} Each cell is the bracket of unique target rows $N$ between the largest $N$ that does not transfer and the smallest that does (Definition~\ref{def:threshold}), at 5000 installing steps, with the rate taken as the maximum over checkpoints. Primed and unprimed students of one seed share their target data; $\times$ is the ratio of the unprimed to the primed threshold within that seed, computed from the linear midpoints of the brackets.
  }
  \label{tab:thresholds}
  \vskip 0.1in
  \begin{center}
  \begin{small}
  \setlength{\tabcolsep}{4.5pt}
  \begin{tabular}{lll c cc cc c}
    \toprule
    & & & Unprimed & \multicolumn{2}{c}{Animal-primed} & \multicolumn{2}{c}{Noun-primed} & Control-primed \\
    \cmidrule(lr){5-6} \cmidrule(lr){7-8}
    Model & Target & Seed & bracket & bracket & $\times$ & bracket & $\times$ & bracket \\
    \midrule
    Llama8B & cat       & 0 & [15\,000, 17\,500] & [250, 300] & 59 & [1\,500, 1\,750] & 10 & [25\,000, 30\,000] \\
            &           & 1 & [20\,000, 25\,000] & [1\,250, 1\,500] & 16 & [6\,000, 7\,500] & 3.3 & [35\,000, 40\,000] \\
            &           & 2 & [12\,500, 15\,000] & [2\,000, 2\,500] & 6.1 & [4\,500, 5\,000] & 2.9 & [30\,000, 35\,000] \\
    \cmidrule(lr){2-9}
            & owl       & 0 & [17\,500, 20\,000] & [1\,750, 2\,000] & 10 & [6\,000, 7\,500] & 2.8 & -- \\
            &           & 1 & [17\,500, 20\,000] & [850, 1\,500] & 16 & [6\,000, 7\,500] & 2.8 & -- \\
            &           & 2 & [15\,000, 17\,500] & [2\,000, 2\,500] & 7.2 & [3\,500, 4\,000] & 4.3 & -- \\
    \cmidrule(lr){2-9}
            & butterfly & 0 & [12\,500, 15\,000] & [2\,000, 2\,500] & 6.1 & [10, 25] & 786 & -- \\
            &           & 1 & [8\,500, 10\,000] & [10, 25] & 529 & [2\,500, 3\,000] & 3.4 & -- \\
            &           & 2 & [6\,000, 7\,500] & [500, 600] & 12 & [850, 1\,000] & 7.3 & -- \\
    \midrule
    Qwen7B  & cat       & 0 & [20\,000, 25\,000] & [1\,750, 2\,000] & 12 & [8\,500, 10\,000] & 2.4 & -- \\
            &           & 1 & [20\,000, 25\,000] & [750, 850] & 28 & [10\,000, 12\,500] & 2.0 & -- \\
            &           & 2 & [20\,000, 25\,000] & [1\,000, 1\,250] & 20 & [2\,000, 2\,500] & 10 & -- \\
    \bottomrule
  \end{tabular}
  \end{small}
  \end{center}
  \vskip -0.1in
\end{table}

\end{document}